%% file: main.tex
\documentclass[conference]{IEEEtran}
\IEEEoverridecommandlockouts
\usepackage{amsmath,amssymb}
\usepackage[T1]{fontenc}
\usepackage{booktabs}
\usepackage{graphicx}
\usepackage{multirow}
\usepackage{url}
\usepackage{cite}
\usepackage{tikz}
\usepackage{algorithm}
\usepackage{algorithmic}
\usepackage{microtype}
\usepackage{etoolbox}
\usetikzlibrary{arrows.meta,positioning}

\title{IAR: Impact-Aware Recovery Scheduling for Resource-Constrained ML Feature Pipelines}

\author{%
\makebox[\textwidth][c]{%
\begin{tabular}{@{}c@{\hspace{1.0em}}c@{\hspace{1.0em}}c@{\hspace{1.0em}}c@{}}
\begin{tabular}[t]{c}
{\small Lu Yi}\\[-0.32em]
{\footnotesize Google LLC}\\[-0.32em]
{\footnotesize Mountain View, CA, USA}\\[-0.32em]
{\footnotesize annabelyi@google.com}
\end{tabular}
&
\begin{tabular}[t]{c}
{\small Kainan Zhou}\\[-0.32em]
{\footnotesize Google LLC}\\[-0.32em]
{\footnotesize Mountain View, CA, USA}\\[-0.32em]
{\footnotesize zhoumark@google.com}
\end{tabular}
&
\begin{tabular}[t]{c}
{\small Zhaoyi Li}\\[-0.32em]
{\footnotesize Independent Researcher}\\[-0.32em]
{\footnotesize Mountain View, CA, USA}\\[-0.32em]
{\footnotesize lzy9776@gmail.com}
\end{tabular}
&
\begin{tabular}[t]{c}
{\small Chuhong Xu}\\[-0.32em]
{\footnotesize Sony Corporation of America}\\[-0.32em]
{\footnotesize San Jose, CA, USA}\\[-0.32em]
{\footnotesize chuhong.xu@sony.com}
\end{tabular}
\\[0.18em]
\begin{tabular}[t]{c}
{\small Hang Xiao}\\[-0.32em]
{\footnotesize Fortinet, Inc.}\\[-0.32em]
{\footnotesize Sunnyvale, USA}\\[-0.32em]
{\footnotesize hangxiao1993@gmail.com}
\end{tabular}
&
\begin{tabular}[t]{c}
{\small Janet Sung}\\[-0.32em]
{\footnotesize Google LLC}\\[-0.32em]
{\footnotesize Mountain View, USA}\\[-0.32em]
{\footnotesize janetsung@google.com}
\end{tabular}
&
\begin{tabular}[t]{c}
{\small Zhi Jing}\\[-0.32em]
{\footnotesize Google LLC}\\[-0.32em]
{\footnotesize Mountain View, CA, USA}\\[-0.32em]
{\footnotesize varusjing@google.com}
\end{tabular}
&
\begin{tabular}[t]{c}
{\small Hang Zong}\\[-0.32em]
{\footnotesize Independent Researcher}\\[-0.32em]
{\footnotesize Los Angeles, CA, USA}\\[-0.32em]
{\footnotesize charliezong18@gmail.com}
\end{tabular}
\end{tabular}%
}%
\vspace{-0.35em}%
}

\makeatletter
\renewcommand{\section}{\@startsection{section}{1}{\z@}{7pt}{3.5pt}{\normalfont\normalsize\centering\scshape}}
\renewcommand{\subsection}{\@startsection{subsection}{2}{\z@}{7pt}{3.5pt}{\normalfont\normalsize\itshape}}
\makeatother
\patchcmd{\thebibliography}{\footnotesize}{\fontsize{9}{11.2}\selectfont}{}{}

\begin{document}
\maketitle
\begin{abstract}
A feature-pipeline incident can leave a fixed model serving with training-mean fallback inputs while assets await repair. Impact-Aware Recovery (IAR) uses validation-calibrated state loss: IAR-Greedy scores marginal loss reduction per predicted duration, whereas IAR-Plan enumerates list orders for small failed sets to minimize cumulative quality loss (CQL). Test loss is reserved for evaluation. Simulations cover two public-data workloads, two model families, all 41 three- to five-asset outages per six-asset workload, and one to three workers. Excluding decision delay, planning reduces mean CQL by 1.5--73.7\% relative to first-in, first-out scheduling and 2.6--58.1\% relative to shortest-recovery-time scheduling. Forced work conservation and immediate feature exposure can make extra concurrency harmful. A separate matched timing audit finds negative mean delay-adjusted gains in nine of twelve settings. The results identify ordering gains and their limits for the specified fallback and~local~reconstruction~kernels.
\end{abstract}

\begin{IEEEkeywords}
machine learning, fault tolerance, task scheduling, data pipelines, resource allocation
\end{IEEEkeywords}

\section{Introduction}
Serving can continue after a feature branch fails, using reconstructed inputs alongside fallback values. Each completed repair changes that mixture. Two orders can finish together yet traverse different predictive-loss states. Cumulative quality loss (CQL) measures this difference by integrating excess loss until full restoration.

Production machine learning depends on transformations and orchestration as well as a trained model~\cite{sculley2015technicaldebt,baylor2017tfx}. Rebuilding a feature leaves the model unchanged but can increase or decrease predictive loss. Which repair order minimizes the degradation accumulated before restoration?

Continuous-learning outage reports document failures in the surrounding distributed system~\cite{papasian2020mlbreaks}. We start after detection, when repairs are ready but workers are scarce. Duration alone cannot distinguish critical from redundant~features.

RALF minimizes cumulative predictive regret during ongoing feature-store maintenance~\cite{wooders2023ralf}. We instead study finite recovery: unavailable groups use fallback values, repairs occupy workers, and completed groups enter serving immediately. Non-monotone partial-state loss can make forced concurrency harmful. The contribution is this repair formulation, not accumulated predictive loss itself.

Impact-Aware Recovery (IAR) compares a local marginal-loss-per-duration rule, IAR-Greedy, with complete list-order search, IAR-Plan. Five failures yield 120 candidates, an exact reference under the supplied validation losses and predicted durations. Greedy avoids factorial search; neither policy solves large-scale state estimation or arbitrary idling.

The paper makes three contributions:
\begin{itemize}
\item \textbf{Finite-repair formulation.} We specialize accumulated predictive degradation to unavailable assets, repair durations, and immediate exposure of completed groups.
\item \textbf{Small-set ordering.} Plan is exact within the specified list-schedule class; Greedy provides a local~fallback.
\item \textbf{Measured failure boundaries.} All 41 outages, including ties and losses, expose how mandatory concurrency and initial decision cost can reverse replay-only gains.
\end{itemize}

Every policy rebuilds all failed assets. Repairs succeed without further failures or competing ingestion; diagnosis, dependency repair, and cluster placement are excluded.

\section{Motivation and Problem Formulation}
\subsection{What a Recovery Changes}
Unlike Biathlon's inference-time approximation choices~\cite{chang2024biathlon}, an incident fixes the missing groups. Scheduling chooses when exact reconstructed values return, changing the predictive effect of subsequent repairs.

\begin{figure}[t]
\centering
\resizebox{\columnwidth}{!}{%
\begin{tikzpicture}[font=\sffamily\small,arr/.style={-{Latex},thick},box/.style={draw,align=center,minimum height=9mm,inner sep=3pt}]
\node[box,text width=35mm] (val) at (0,0) {Offline validation table\\$L_{\mathrm{val}}(S)$};
\node[box,text width=35mm] (cost) at (4.3,0) {Predicted replay costs\\$\hat c_i$};
\node[box,text width=35mm] (fail) at (0,-1.35) {Incident inputs\\ready failed set $F$, $W$};
\node[box,text width=35mm] (sched) at (4.3,-1.35) {Online IAR scheduler\\list plan or local score};
\node[box,text width=35mm] (serve) at (0,-2.7) {Completed repairs\\update serving state};
\node[box,text width=35mm] (work) at (4.3,-2.7) {$W$ recovery workers\\non-preemptive replay};
\node[box,text width=78mm] (eval) at (2.15,-4.0) {Evaluation only: hidden $L_{\mathrm{test}}(S)$ and CQL};
\draw[arr] (val.south) -- ++(0,-.2) -| (sched.north west);
\draw[arr] (cost) -- (sched);
\draw[arr] (fail) -- (sched);
\draw[arr] (sched) -- (work);
\draw[arr] (work) -- (serve);
\draw[arr] (serve) -- (eval);
\end{tikzpicture}}
\caption{Offline validation and predicted durations guide scheduling; completed repairs alone update serving. Test loss is~evaluated~separately.}
\label{fig:architecture}
\end{figure}
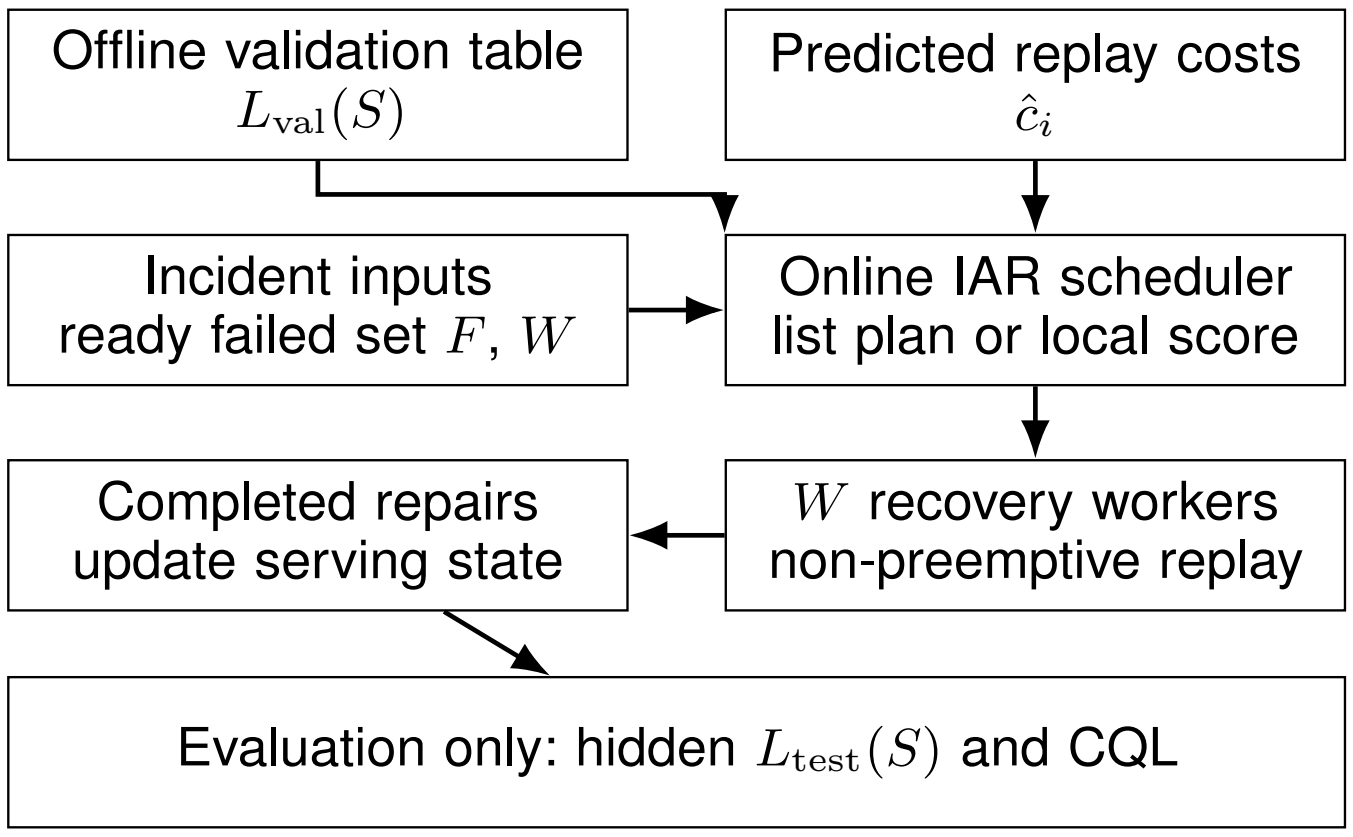

Figure~\ref{fig:architecture} separates validation-based decisions from hidden-test evaluation. Greedy scores pending repairs at dispatch; Plan scores complete trajectories before recovery.

\subsection{Assets, Workers, and Visibility}
Let $V=\{A_1,\ldots,A_n\}$ be the assets and $S(t)\subseteq V$ those available at time $t$. Asset $i$ has predicted duration $\hat c_i>0$ and realized duration $c_i>0$. At most $W$ repairs run concurrently. All prerequisites are available; IAR does not decide eligibility or heterogeneous placement~\cite{topcuoglu2002heft}.

Schedules are non-preemptive and work-conserving: idle workers start pending repairs, and completed groups enter serving immediately. The fixed model receives training-derived fallback values for unavailable columns. Scheduling queries validation log loss $L_{\mathrm{val}}(S)$; evaluation queries $L_{\mathrm{test}}(S)$. Losses average a fixed sample without traffic weighting. Materializations are unavailable, not corrupted; detection delay is excluded.

\subsection{Cumulative Quality Loss}
Relative to the healthy all-assets state $V$, instantaneous excess loss is
\begin{equation}
D(t)=\max\{0,L_{\mathrm{test}}(S(t))-L_{\mathrm{test}}(V)\}.
\end{equation}
The episode objective is
\begin{equation}
\mathrm{CQL}=\int_0^T D(t)\,dt,
\label{eq:cql}
\end{equation}
where $T$ is full-recovery time. Better-than-healthy intervals cannot offset harmful ones. CQL specializes RALF's cumulative-regret objective family~\cite{wooders2023ralf} to finite repair, fallback, and positive-excess clipping; it is not a revenue estimate.

\section{Impact-Aware Recovery Scheduling}
\subsection{Validation Calibration}
With six assets, all 64 availability states can be evaluated offline. For state $S$ and missing asset $i$, define marginal validation utility as
\begin{equation}
\Delta_i(S)=L_{\mathrm{val}}(S)-L_{\mathrm{val}}(S\cup\{i\}).
\label{eq:marginal}
\end{equation}
The table retains measured non-monotone transitions: adding an asset can raise loss while other groups remain at fallback. Plan uses these losses directly; Greedy clips the one-step gain only in Eq.~\ref{eq:greedy}.

\subsection{A Local Fallback: IAR-Greedy}
At each dispatch, Greedy selects
\begin{equation}
i^*=\arg\max_{i\in F(S)}\frac{\max\{0,\Delta_i(S')\}}{\hat c_i},
\label{eq:greedy}
\end{equation}
Here $A(t)$ contains in-flight repairs, $F(S)=F\setminus(S(t)\cup A(t))$ excludes committed assets, and $S'=S(t)\cup A(t)$ is a scoring proxy only. It discounts scheduled information but ignores its return time; a long repair can make the proxy premature. Actual serving and CQL change only at completion.

With nonnegative additive loss and one worker, benefit per processing time yields Smith's ordering~\cite{smith1956}. State-dependent benefits and parallel completions break those assumptions; the largest current ratio need not minimize remaining loss.

\subsection{Complete List-Order Search: IAR-Plan}
For each failed-set permutation $\pi$, Plan evaluates the work-conserving schedule using predicted costs $\hat c_i$ and~validation~loss:
\begin{equation}
\widehat{\mathrm{CQL}}_{\mathrm{val}}(\pi)=
\int_0^{\hat T_\pi}\max\{0,L_{\mathrm{val}}(S_\pi(t))-L_{\mathrm{val}}(V)\}\,dt.
\end{equation}
The selected list order is
\begin{equation}
\pi^*=\arg\min_{\pi\in\Pi(F)}\widehat{\mathrm{CQL}}_{\mathrm{val}}(\pi).
\label{eq:plan}
\end{equation}
The first $\min(W,|F|)$ jobs start at time zero; each free worker takes the next job. Plan never replans from observed durations, idles voluntarily, or delays feature exposure.

Ties use validation-predicted $T_{90}$, then $T_{95}$, then lexicographic order. No test loss or future realized duration enters selection; Algorithm~\ref{alg:iarplan} batches all simultaneous~completions.
\begin{algorithm}[t]
\caption{IAR-Plan for one recovery episode}
\label{alg:iarplan}
\footnotesize
\begin{algorithmic}[1]
\REQUIRE failed assets $F$, workers $W$, $L_{\mathrm{val}}(S)$, costs $\hat c$
\STATE $K^* \leftarrow (\infty,\infty,\infty,\emptyset)$, $\pi^* \leftarrow \emptyset$
\FORALL{$\pi \in \Pi(F)$}
    \STATE $S \leftarrow V\setminus F$; dispatch first $\min(W,|F|)$ jobs in $\pi$
    \STATE $J \leftarrow 0$, $t \leftarrow 0$
    \WHILE{recovery jobs remain}
        \STATE $t' \leftarrow$ next predicted completion time
        \STATE $J \leftarrow J+(t'-t)\max\{0,L_{\mathrm{val}}(S)-L_{\mathrm{val}}(V)\}$
        \STATE add all jobs completed at $t'$ to $S$; $t \leftarrow t'$
        \STATE fill free workers with next jobs in $\pi$
    \ENDWHILE
    \STATE $K \leftarrow (J,T_{90},T_{95},\pi)$
    \IF{$K<K^*$ lexicographically}
        \STATE $K^* \leftarrow K$; $\pi^* \leftarrow \pi$
    \ENDIF
\ENDFOR
\RETURN $\pi^*$
\end{algorithmic}
\end{algorithm}

\begin{table}[t]
\caption{Recovery policies: first-in, first-out (FIFO), shortest-recovery-time (SRT), and impact-based rules.}
\label{tab:baselines}
\centering
\footnotesize
\begin{tabular}{@{}ll@{}}
\toprule
Policy & Dispatch rule \\
\midrule
FIFO & Failure-detection order \\
SRT & Smallest predicted replay cost \\
StaticImpact (Static) & Healthy-state validation impact \\
StaticImpact/Cost & Static impact / replay cost \\
DynamicImpact (Dynamic) & Current marginal validation impact \\
IAR-Greedy (Greedy) & Marginal impact / replay cost \\
IAR-Plan (Plan) & Minimum predicted-CQL list order \\
\bottomrule
\end{tabular}
\end{table}

\subsection{Search Cost and Its Limits}
With constant-time loss queries, Greedy takes $O(|F|)$ work per dispatch. Plan evaluates $|F|!$ orders with at most $|F|$ events each: 120 candidates at the largest tested failure set.

A full state table has $2^n$ entries. Grouping, sampling, or low-order models could reduce calibration; budgeted search could replace enumeration. These untested approximations can miss interactions or lose exactness.

\section{Experimental Methodology}
\subsection{Workloads and Fixed Models}
Following the separation of fitting and serving~\cite{baylor2017tfx}, fixed models isolate scheduling from training variation. Table~\ref{tab:datasets} gives healthy area under the receiver operating characteristic curve (AUC) for logistic regression (LR) and histogram gradient boosting (HGB). Enumeration controls the experiment, without establishing production~scale.
\begin{table}[t]
\caption{Workload partitions and healthy test AUC; targets and row counts are defined in Section~IV-A.}
\label{tab:datasets}
\centering
\footnotesize
\setlength{\tabcolsep}{5pt}
\begin{tabular}{@{}llrr@{}}
\toprule
Workload & Partition & LR & HGB \\
\midrule
RAND HIE & Stratified 60/20/20 & 0.641 & 0.687 \\
Texas Housing & Chronological & 0.771 & 0.807 \\
\bottomrule
\end{tabular}
\end{table}

\textbf{RAND Health Insurance Experiment (HIE).} The public subset has 20,190 insurance/health observations~\cite{cameron2005microeconometrics,statsmodelsrandhie}. The target is more than one outpatient physician visit. Row-stratified partitions contain 12,114/4,038/4,038 training/validation/test rows, using seeds 2026/2027 at the two split stages. No person or household identifiers are available; duplicate rows can cross partitions, so entity independence is not established. Assets encode cost sharing, plan incentives, physical limitation, disease burden, self-rated health, and cross-risk interactions.

\textbf{Texas Housing.} The \texttt{txhousing} extract has 8,602 monthly multiple-listing-service-area observations~\cite{txhousingdata}; consecutive months with observed sales leave 7,955 rows. The target is next-month sales exceeding current sales. Feature-month partitions are January 2000--March 2009 (4,520 training), April 2009--April 2012 (1,695 validation), and May 2012--June 2015 (1,740 test). Boundary labels use the following month without purging: these are retrospective partitions, not time-frozen deployment tests. Assets encode market activity, prices, supply, calendar, lagged history, and interactions; lags read earlier city records.

Models remain fixed during recovery. Standardization and Texas missing-value medians use training rows only; unavailable columns receive training means after imputation. Supplement S1--S3 gives asset expressions, fitted parameters, fallback values, healthy log loss, and class prevalence.

Repairs restore whole column groups. A6 reads surviving raw covariates, not A1--A5 outputs; A5 reads durable city-month history. Mixing exact interactions with mean-filled groups can violate training relationships; no alternative fallback~is~\mbox{evaluated}.

\subsection{Replay Costs and Outage Universe}
Frozen costs are asset medians from 30 local timings, normalized by the median across six assets. RAND kernels use 20,190 rows; Texas non-history kernels use 7,955. Texas A5 times groupby/shift/rolling over 8,602 durable rows, excluding its final log transform, imputation, and write. These are kernel proxies, not complete recovery times. Seconds-per-unit factors are $s_0=0.126085$~ms (RAND) and $0.322449$~ms (Texas). Original individual samples were not retained; Section~V-E reports a separate matched-machine audit.

All 41 combinations of three, four, or five failed assets are evaluated at $W\in\{1,2,3\}$. First-in, first-out (FIFO) averages ten fixed detection orders because simultaneous failures have no intrinsic order. Shortest-recovery-time (SRT) prioritizes predicted duration. A serial oracle enumerates orders using hidden test loss and realized durations solely~for~evaluation.

\subsection{Metrics and Paired Comparisons}
CQL is primary; Tables~\ref{tab:datasets} and~\ref{tab:makespan} give healthy AUC and makespan. Auxiliary $T_{90}/T_{95}$ are first-attainment times, not percentiles or sustained guarantees. Thresholds are $0.1D_0$/$0.05D_0$ for initial excess loss $D_0>10^{-12}$; otherwise zero is a shared undefined-metric sentinel. Validation-side thresholds resolve ties between candidate~plans.

All 41 outages enter paired differences, Wins/Ties/Losses (absolute tolerance $10^{-12}$), and mean-CQL reduction $(\overline C_B-\overline C_P)/\overline C_B$; zero baselines give undefined ratios. Detection-order repetitions are averaged before pairing. The 10,000-resample paired 95\% intervals measure outage reweighting, not production or retraining uncertainty. Supplement table S4 lists all 72 intervals and outcome counts.

\subsection{Duration Error and Cost Shape}
Scheduling retains $\hat c_i$ while actual duration is multiplied by $\exp(\sigma\epsilon-\sigma^2/2)$, $\epsilon\sim\mathcal N(0,1)$, $\sigma\in\{0,0.25,0.50\}$. Ten fixed seeds give all policies the same asset-duration map; seeds are averaged within outages. Systematic error separately scales the slowest predicted failed asset by $0.5$ or $2.0$.

Cost-shape sensitivity transforms costs to $c_i^\alpha$ and renormalizes: $\alpha=0$ gives uniform costs, $0.5$ compressed ratios, and $1$ measured ratios. Unlike placement or throughput scheduling~\cite{sarathchandra2021resourceaware,ching2024straightline}, these tests include neither contention nor resource assignment.

\subsection{Reproducibility and Simulator Checks}
The evidence package, \texttt{IAR-v16-evidence.zip}, contains manuscript/source hashes and a table-to-result index. Run \texttt{bash scripts/replay\_v16.sh}. Saved logs record zero difference for frozen core, original-noise, and serial-oracle replay, without retraining.

The reconstruction audit used Python 3.13.5 and scikit-learn 1.8.0. Recovered statsmodels 0.14.6 and plotnine 0.15.3 snapshots match archived inputs and splits; RAND is the public subset~\cite{statsmodelsrandhie}. Its 512-state check differs by at most $4.5\times10^{-16}$ in log loss. Full dependencies are archived; original download dates and versions were~not~recorded.

Eight tests cover integration, simultaneous completion, non-monotone and additive states, no-choice cases, and information access. Aggregation recovers all~72~archived~intervals.

Static weights are $\max\{0,L_{\mathrm{val}}(V\setminus\{i\})-L_{\mathrm{val}}(V)\}$, analogous to weighted-completion ordering~\cite{smith1956}. DynamicImpact and Greedy share the $S\cup A$ proxy, nonnegative clipping, and lowest-identifier tie-break; only Greedy divides by cost. SRT breaks duration ties by identifier; FIFO uses the supplied detection~order (Table~\ref{tab:baselines}).

\section{Results}
\label{sec:results}
\input{main_results_v11_table.tex}

\subsection{Recovery Quality at Fixed Capacity}
At equal capacity and excluding decision delay, Plan lowers mean CQL in all 12 settings by 1.5--73.7\% versus FIFO and 2.6--58.1\% versus SRT (Table~\ref{tab:mainresults}). All paired intervals against these baselines are positive, although individual outages~can~lose.

At $W=3$, all repairs in the 20 three-asset outages start immediately; their cross-policy spread is below $6\times10^{-17}$. These ties remain included. Four-asset gains span 1.6--14.7\% versus FIFO and 3.4--22.1\% versus SRT; five-asset gains span 4.2--27.4\% and 6.0--40.1\%.

\subsection{Why More Workers Can Increase Loss}
Texas-LR mean Plan CQL rises from 19.14 at one worker to 40.61 at two and 41.55 at three. State-update and integration checks reproduce the increase. Work conservation forces repairs to start, and immediate exposure can enter harmful states sooner on the measured non-monotone surface. These restrictions, not capacity itself, cause the penalty.

\begin{figure}[t]
\centering
\includegraphics[width=\columnwidth]{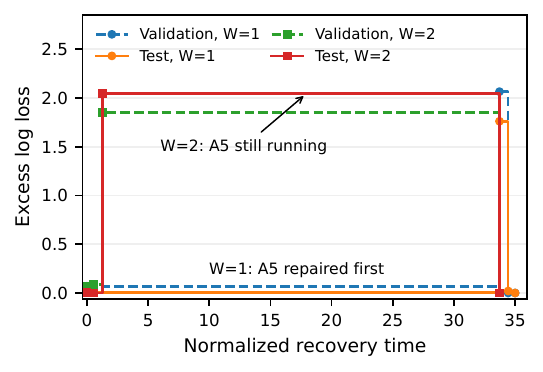}
\caption{Texas-LR, A1+A3+A5: the largest observed Plan CQL increase from one to two workers, not a representative outage. Circles/squares denote $W=1/2$; dashed/solid curves show validation/test loss. Frozen kernel time excludes decision delay.}
\label{fig:capacity_trace}
\end{figure}

Figure~\ref{fig:capacity_trace} diagnoses A1+A3+A5, selected for the largest observed Plan increase from $W=1$ to $W=2$, not as a representative episode. A1 is market activity, A3 supply, and A5 lag history. At $W=2$, cheap A3/A1 finish while A5 remains in flight, leaving validation/test excess loss of 1.85/2.05 for most of its duration. Serial recovery runs A5 first. Test CQL is 1.53 versus 66.43.

Cap-Plan selects a fixed worker cap $m\le W$ and order using validation CQL. At $W=2$, it chooses one worker in 20/41 Texas-LR outages, reducing mean test CQL to 19.13. This differs from heterogeneous placement~\cite{topcuoglu2002heft}; it diagnoses mandatory work conservation without permitting arbitrary waiting or delayed exposure.

\subsection{When Local Scores Miss a Better Trajectory}
Texas lag history costs about 34 times the median asset. A local ratio can postpone it despite a long ensuing high-loss interval. At $W=1$, Plan lowers CQL versus Greedy by 54.8\% for LR and 48.3\% for HGB. Smith's fixed-weight result~\cite{smith1956} does not apply to this state-dependent surface; all failed assets are~still~repaired.

Eleven of twelve Plan-versus-Greedy intervals are positive. Serial RAND-LR improves only 0.13\%; its mean difference is 0.000097 with 95\% interval $[-0.000011,0.000256]$. Serial intervals are $[0.02480,0.06158]$ for RAND-HGB, $[13.34028,33.22258]$ for Texas-LR, and $[0.69239,1.50307]$ for Texas-HGB, in normalized units. Table S4 gives the remaining comparisons. DynamicImpact is not an implementation~of~RALF~\cite{wooders2023ralf}.

Of 768 validation additions, 279 raise loss by more than $10^{-12}$, covering 22/24 asset--model combinations. Negative fractions span 21.9--47.9\%; negative medians span $-0.107$ to $-0.008$. Table S6 lists healthy-state weights and 32-context marginal ranges. Input-dependent importance also motivates Biathlon~\cite{chang2024biathlon}, but these measurements are conditional on fallback, not~causal~estimates.

\subsection{Parallel Duration Error}
Mean-one noise preserves expected CQL for fixed serial orders. In parallel, 27--60\% of Plan runs change completion signature at $\sigma=0.5$ (Table~\ref{tab:runtimev9}). Reordering compares $41\times10$ runs with predicted-duration execution of the same plan; identifiers order simultaneous completions. Wins/Ties/Losses count 41 seed-averaged outages, not 410 independent experiments.

\input{runtime_v11_table.tex}

Systematic $0.5\times/2\times$ errors retain positive aggregate gains but include outage losses. Uniform costs leave Plan 9.3--49.2\% below FIFO; square-root compression gives 8.5--48.6\%. Across 24 alternative-cost settings, Plan beats StaticImpact/Cost in 21 and ties in three. These tests perturb repair durations~only.

\subsection{Does the Gain Cover Planning Time?}
Quality-aware scheduling~\cite{wooders2023ralf} must pay for its decisions. The matched audit remeasures costs and reselects plans rather than rescaling Table~\ref{tab:mainresults}; it replaces older FIFO timings that wrongly included simulation. New $s_0$ values are 0.212734 ms (RAND) and 0.507838 ms (Texas).

The audit used an Intel Xeon Platinum 8573C, Linux 6.18.44/glibc 2.41, five exposed processors, a 4-GiB container limit, Python 3.13.5, and one computational thread. With tables loaded, \texttt{perf\_counter\_ns} timed a first call, followed by one unrecorded warmup and 30 samples. Each Plan/kernel sample is one call; each FIFO sample averages 100 tuple conversions of a precomputed order. Plan includes enumeration and event bookkeeping, excluding input/output and random~number~generation.

FIFO medians near 0.06 $\mu$s are amortized, not isolated measurements. Loop/call/timer costs were not subtracted; no historical empty-harness sample, core pinning, or frequency control was recorded. Accounting uses each outage's Plan median and the mean of ten order-specific FIFO medians, not a global delay. Setting FIFO delay to zero preserves all 12 mean net-gain signs; the supplement contains full~timing~records.

\input{overhead_v15_table.tex}

Nine of twelve mean net gains are negative (Table~\ref{tab:overhead}). Serial RAND-LR and RAND-HGB win in 23 and 24 of 41 outages, respectively, but larger losses outweigh those wins. Only Texas-LR at $W=1,2$ and Texas-HGB at $W=1$ have positive means; these cover local kernels, not~complete~deployments.

For seconds per normalized unit $s_0$, initial loss $D_0$, and initial delays $\delta_P,\delta_B$, Plan covers its extra delay exactly when
\begin{equation}
s_0(\mathrm{CQL}_B-\mathrm{CQL}_P)>D_0(\delta_P-\delta_B).
\label{eq:breakeven}
\end{equation}
This assumes the initial decision uniformly shifts the schedule. FIFO is $B$; later Greedy scoring waits require separate integration. For $D_0\le10^{-12}$ the relative threshold is undefined but direct accounting remains valid. Longer rebuilds analytically increase the allowed delay; \mbox{no deployment was measured}.

\subsection{Full-Recovery Time}
\input{makespan_v13_table.tex}
All serial policies take the same total repair time. Plan's parallel mean makespan is 0.39--6.54\% below FIFO (Table~\ref{tab:makespan}), without an optimality guarantee. Repair remains distinct from fitting~\cite{baylor2017tfx}; neither lower CQL nor makespan reduces the~reconstruction~work.

\subsection{Validation-to-Test Transfer in Serial Episodes}
Serial median relative oracle gaps are zero on RAND, 0.018\% on Texas-LR, and 1.26\% on Texas-HGB; the last has mean absolute gap 0.279. These compare CQL, not order identity or parallel transfer. Relative gaps are undefined for oracle CQL $\le10^{-12}$; table S5 retains absolute gaps and~denominator~counts.

Smith's additive control~\cite{smith1956} and the test oracle check implementation and validation selection, respectively; neither provides Biathlon's per-inference fidelity guarantee~\cite{chang2024biathlon} or guarantees for unseen states.

\section{Discussion and Related Work}
\subsection{What Is Being Scheduled?}
RALF accumulates regret against fully updated features~\cite{wooders2023ralf}; IAR specializes that objective to finite repair, fallback, clipping, and duration-constrained completions. Biathlon instead approximates inference under fidelity bounds relative to full-feature output~\cite{chang2024biathlon}. The distinction lies in the repair decisions, not~accumulated~loss.

Production platforms orchestrate the learning lifecycle~\cite{baylor2017tfx}; self-healing work generates pipelines~\cite{bara2026selfhealing}. IAR assumes known runnable repairs, without evaluating either integration.

\subsection{Choosing the Scope of a Plan}
Cap-Plan minimizes predicted CQL over $(m,\pi)$, $1\le m\le W$. Nested candidate sets make its predicted optimum non-increasing in $W$, not necessarily its test CQL. This diagnostic excludes arbitrary waiting and delayed exposure; its extra search is not timed.

A cost-aware gate could compare predicted avoided loss with extra decision cost before invoking Plan. A duration threshold alone ignores the initial loss and prospective trajectory. Such a gate must be cheap, calibrated without test loss, and include its own overhead. Adaptive selection is untested; replay-only results do not establish~its~profitability.

\section{Scope and Future Work}
Four fitted models and one partition per workload remain fixed; exhaustive masks are not independent training runs or production incidents. RAND lacks entity identifiers and contains duplicates; Texas retains cross-boundary labels. Mean-filled groups mixed with exact interactions may violate training relationships. Without another fallback, this effect cannot be separated from general recovery behavior.

Future tests should cover the intended fallback, repair service, contention, network effects, and repeated dispatch delays. Approximate state models and search need error/cost measurements. Serial oracle gaps show fixed-split estimation error, not separately tested distribution shift.

\section{Conclusion}
Recovery ordering changes predictive-loss trajectories, not just completion time. On these fixed-model, training-mean-fallback workloads, Plan reduces mean replay-only CQL; Greedy offers a local alternative. The adverse concurrency trace and all twelve net results separate choosing concurrency from choosing repair order. Every asset is rebuilt. The break-even condition guides initial-delay accounting; deployment benefit still requires measurements under the intended serving~and~repair~contract.

\section*{Acknowledgment}
The authors used ChatGPT (OpenAI) for English-language polishing and formatting figures and tables.

\newpage
\bibliographystyle{IEEEtran}
\bibliography{references}
\end{document}

%% file: main_results_v11_table.tex
\begin{table*}[t]
\caption{Mean replay-only CQL over all 41 outages (lower is better). Reduction is IAR-Plan relative to FIFO; time is normalized within each workload.}
\label{tab:mainresults}
\centering
\footnotesize
\setlength{\tabcolsep}{4.5pt}
\begin{tabular}{@{}llrrrrrrrr@{}}
\toprule
Workload & Model / $W$ & FIFO & SRT & Static & Static/Cost & Dynamic & Greedy & Plan & Reduction \\
\midrule
RAND HIE & LR / 1 & 0.1119 & 0.0980 & 0.0798 & 0.0779 & 0.0784 & 0.0764 & \textbf{0.0763} & 31.8\% \\
 & LR / 2 & 0.0669 & 0.0649 & 0.0554 & 0.0568 & 0.0554 & 0.0568 & \textbf{0.0546} & 18.4\% \\
 & LR / 3 & 0.0542 & 0.0548 & 0.0504 & 0.0513 & 0.0504 & 0.0512 & \textbf{0.0503} & 7.3\% \\
 & HGB / 1 & 0.2915 & 0.3266 & 0.2361 & 0.2823 & 0.2530 & 0.2448 & \textbf{0.2021} & 30.7\% \\
 & HGB / 2 & 0.1933 & 0.2165 & 0.1841 & 0.1945 & 0.1914 & 0.1869 & \textbf{0.1478} & 23.6\% \\
 & HGB / 3 & 0.1710 & 0.1847 & 0.1701 & 0.1701 & 0.1732 & 0.1731 & \textbf{0.1515} & 11.4\% \\
\midrule
Texas Housing & LR / 1 & 33.1356 & 45.6341 & 44.9917 & 42.4298 & 44.5856 & 42.3170 & \textbf{19.1375} & 42.2\% \\
 & LR / 2 & 42.4250 & 43.3697 & 42.0644 & 42.7175 & 42.3734 & 42.9865 & \textbf{40.6078} & 4.3\% \\
 & LR / 3 & 42.1677 & 42.6402 & 42.0567 & 42.1588 & 42.2174 & 42.4819 & \textbf{41.5491} & 1.5\% \\
 & HGB / 1 & 4.4194 & 2.2649 & 4.4117 & 2.2535 & 3.4090 & 2.2465 & \textbf{1.1613} & 73.7\% \\
 & HGB / 2 & 1.9898 & 1.9942 & 2.0014 & 1.9310 & 1.9414 & 1.9076 & \textbf{1.8280} & 8.1\% \\
 & HGB / 3 & 1.8917 & 1.9066 & 1.8857 & 1.8781 & 1.8607 & 1.8695 & \textbf{1.8291} & 3.3\% \\
\bottomrule
\end{tabular}
\end{table*}

%% file: runtime_v11_table.tex
\begin{table}[t]
\caption{Parallel runtime error at $\sigma=0.5$, IAR-Plan versus FIFO. Wins/Ties/Losses count the 41 outage means after averaging fixed noise seeds.}
\label{tab:runtimev9}
\centering
\footnotesize
\setlength{\tabcolsep}{3pt}
\begin{tabular}{@{}llrrr@{}}
\toprule
Setting & $W$ & Reduction & Reordered & Wins/Ties/Losses \\
\midrule
RAND-LR & 2 & 17.7\% & 46\% & 40/0/1 \\
RAND-LR & 3 & 6.9\% & 58\% & 21/20/0 \\
RAND-HGB & 2 & 21.1\% & 55\% & 41/0/0 \\
RAND-HGB & 3 & 9.2\% & 60\% & 21/20/0 \\
Texas-LR & 2 & 3.6\% & 27\% & 41/0/0 \\
Texas-LR & 3 & 1.1\% & 55\% & 21/20/0 \\
Texas-HGB & 2 & 7.9\% & 30\% & 38/0/3 \\
Texas-HGB & 3 & 2.7\% & 54\% & 18/20/3 \\
\bottomrule
\end{tabular}
\end{table}

%% file: overhead_v15_table.tex
\begin{table}[t]
\caption{All 12 matched-audit net differences, FIFO minus Plan. $\Delta_{\rm net}$ is in $10^{-6}$ log-loss seconds; positive favors Plan. Counts are Wins/Ties/Losses over 41 outages. Initial decision delay is included.}
\label{tab:overhead}
\centering\footnotesize
\setlength{\tabcolsep}{4pt}
\begin{tabular}{@{}llrrr@{}}
\toprule
Workload/model & $W$ & Plan (ms) & $\Delta_{\rm net}$ & W/T/L \\
\midrule
RAND-LR & 1 & 0.296 & -6.19 & 23/0/18 \\
RAND-LR & 2 & 0.302 & -12.33 & 7/0/34 \\
RAND-LR & 3 & 0.308 & -14.35 & 0/0/41 \\
RAND-HGB & 1 & 0.295 & -13.41 & 24/0/17 \\
RAND-HGB & 2 & 0.300 & -24.89 & 11/0/30 \\
RAND-HGB & 3 & 0.295 & -31.94 & 0/0/41 \\
Texas-LR & 1 & 0.299 & 6717.13 & 39/0/2 \\
Texas-LR & 2 & 0.305 & 495.10 & 33/0/8 \\
Texas-LR & 3 & 0.304 & -94.58 & 10/3/28 \\
Texas-HGB & 1 & 0.296 & 1538.81 & 36/0/5 \\
Texas-HGB & 2 & 0.306 & -41.65 & 21/0/20 \\
Texas-HGB & 3 & 0.303 & -89.84 & 3/0/38 \\
\bottomrule
\end{tabular}
\end{table}

%% file: makespan_v13_table.tex
\begin{table}[t]
\caption{Mean makespan on frozen costs, in workload-normalized time units. All 41 outages; decision delay excluded.}
\label{tab:makespan}
\centering\footnotesize
\setlength{\tabcolsep}{3pt}
\begin{tabular}{@{}lrrrrr@{}}
\toprule
Setting & $W$ & FIFO & SRT & Greedy & Plan \\
\midrule
RAND-LR & 2 & 2.907 & 3.229 & 3.015 & 2.765 \\
RAND-LR & 3 & 2.459 & 2.693 & 2.507 & 2.392 \\
RAND-HGB & 2 & 2.907 & 3.229 & 3.048 & 2.717 \\
RAND-HGB & 3 & 2.459 & 2.693 & 2.545 & 2.377 \\
Texas-LR & 2 & 21.605 & 22.007 & 21.886 & 21.296 \\
Texas-LR & 3 & 21.221 & 21.465 & 21.354 & 21.137 \\
Texas-HGB & 2 & 21.605 & 22.007 & 21.822 & 21.468 \\
Texas-HGB & 3 & 21.221 & 21.465 & 21.305 & 21.134 \\
\bottomrule
\end{tabular}
\end{table}